%% file: main.tex
\def\BuildNamed{}
\newif\ifanon\anontrue
\newif\ifdraft\draftfalse
\ifdefined\BuildNamed\anonfalse\fi

\RequirePackage{iftex}
\ifXeTeX
  \def\tgfam#1#2{\DeclareFontFamily{TU}{#1}{}%
    \DeclareFontShape{TU}{#1}{m}{n}{<->"[#2-regular.otf]:mapping=tex-text"}{}%
    \DeclareFontShape{TU}{#1}{bx}{n}{<->"[#2-bold.otf]:mapping=tex-text"}{}%
    \DeclareFontShape{TU}{#1}{m}{it}{<->"[#2-italic.otf]:mapping=tex-text"}{}%
    \DeclareFontShape{TU}{#1}{bx}{it}{<->"[#2-bolditalic.otf]:mapping=tex-text"}{}%
    \DeclareFontShape{TU}{#1}{m}{sl}{<->ssub*#1/m/it}{}%
    \DeclareFontShape{TU}{#1}{bx}{sl}{<->ssub*#1/bx/it}{}%
    \DeclareFontShape{TU}{#1}{b}{n}{<->ssub*#1/bx/n}{}%
    \DeclareFontShape{TU}{#1}{b}{it}{<->ssub*#1/bx/it}{}%
    \DeclareFontShape{TU}{#1}{m}{sc}{<->ssub*#1/m/n}{}}
  \tgfam{ptm}{texgyretermes}\tgfam{phv}{texgyreheros}\tgfam{pcr}{texgyrecursor}
\fi

\documentclass[journal]{IEEEtran}

\usepackage{cite}
\usepackage{amsmath,amssymb,amsfonts}
\usepackage{graphicx}
\usepackage{booktabs}
\usepackage{array}
\usepackage{multirow}
\usepackage{siunitx}
\usepackage{xcolor}
\usepackage[hidelinks]{hyperref}
\hypersetup{pdftitle={Slope-Aware Resistive Force Theory for Learning Quadruped Locomotion on Loose Granular Slopes}}
\ifanon
  \hypersetup{pdfauthor={}, pdfsubject={}, pdfkeywords={}}
\else
  \hypersetup{pdfauthor={A. Mishra et al.}}
\fi

\graphicspath{{figures/}}
\newcommand{\inclfig}[2]{\ifanon\IfFileExists{figures/anon/#2.pdf}{\includegraphics[width=#1]{anon/#2}}%
{\inclfigplain{#1}{#2}}\else\inclfigplain{#1}{#2}\fi}
\newcommand{\inclfigplain}[2]{\IfFileExists{figures/#2.pdf}{\includegraphics[width=#1]{#2}}%
{\fbox{\parbox[c][3cm][c]{0.95#1}{\centering\color{red}[figure \detokenize{#2}.pdf in preparation]}}}}

\newcommand{\anonor}[2]{\ifanon#1\else#2\fi}

\newcommand{\fieldface}{\anonor{a gravel quarry slope}{a gravel slope at Calcestruzzi}}

\newcommand{\levelrft}{3D-RFT}
\newcommand{\sloperft}{slope-aware 3D-RFT}
\newcommand{\ct}{c_t}
\newcommand{\Sloperft}{Slope-aware 3D-RFT}
\newcommand{\levelct}{3D-RFT\,+\,$c_t$}
\newcommand{\slopect}{slope-aware 3D-RFT\,+\,$c_t$}

\newcommand{\pconv}{Conv-RL}
\newcommand{\plevel}{3D-RFT}
\newcommand{\pslopeonly}{Slope-3D-RFT}
\newcommand{\plevelpen}{3D-RFT+P}
\newcommand{\pslopepen}{Slope-3D-RFT+P}
\newcommand{\calc}{\anonor{a gravel quarry}{Calcestruzzi}}

\newcommand{\pegasus}{\anonor{a custom quadruped}{Pegasus}}
\newcommand{\pegasuslabel}{\anonor{Custom}{Pegasus}}

\begin{document}

\title{Slope-Aware Resistive Force Theory for Learning Quadruped Locomotion on Loose Granular Slopes}

\ifanon
\author{}
\markboth{IEEE Robotics and Automation Letters. Preprint version.}{Slope-Aware RFT for Quadruped Locomotion on Granular Slopes}
\else
\author{Ashutosh~Mishra, Giulio~Turrisi, Victor~Barasuol and Claudio~Semini%
\thanks{The authors are with the Dynamic Legged Systems (DLS) lab, Istituto Italiano di Tecnologia (IIT), Genoa,
Italy (e-mail: firstname.lastname@iit.it).}%
\thanks{This work has been submitted to the IEEE for possible publication. Copyright may be transferred without notice,
after which this version may no longer be accessible.}}
\markboth{Submitted to IEEE Robotics and Automation Letters}{Mishra \MakeLowercase{\textit{et al.}}: Slope-Aware
RFT for Quadruped Locomotion on Granular Slopes}
\fi

\maketitle

\input{sections/abstract}

\input{sections/introduction}

\input{sections/related_work}
\input{sections/contact_models}
\input{sections/policy_learning}
\input{sections/material}
\input{sections/finding_contact}
\input{sections/finding_slope}
\input{sections/conclusion}

\ifanon\else
\section*{Acknowledgment}
We acknowledge that the research activity herein was carried out using the IIT Franklin HPC infrastructure; we
gratefully acknowledge IIT and its HPC Team for their support and assistance on the IIT High Performance Computing
Infrastructure.
\fi

\bibliographystyle{IEEEtran}
\bibliography{references}

\end{document}

%% file: sections/abstract.tex
\begin{abstract}
Legged robots exploring planetary and volcanic terrain must climb loose granular slopes, where their feet sink and slip. Reinforcement learning (RL) policies trained on rigid terrain
do not account for this, and granular simulators such as the material point method (MPM) are too slow to run inside RL training. Resistive force theory (RFT) models granular forces fast enough for training, but its 3D form for level beds, 3D-RFT, overstates the
support of a tilted sand bed. We propose \textit{slope-aware 3D-RFT}, which adds to 3D-RFT an analytical directional slope
model that weakens the support of the sand depending on the tilt of the bed relative to its angle of repose. We identify it from implicit MPM simulations of sand at three friction levels, one of them a model of Etna sand calibrated
against bench tests, and the model reduces the foot-force error of 3D-RFT in sand 2.2 times. We then train policies for the Aliengo quadruped. In simulation, rigid-terrain policies fail on a loose gravel slope from about \SI{24}{\degree}, while those trained with either RFT model climb it. With the same RFT-computed terrain penalties, our slope-aware 3D-RFT policies earn \SI{15.2}{\percent} more total reward on a \SI{35}{\degree} sand slope than 3D-RFT ones, and when both are fine-tuned on slopes, the slope-aware ones use \SI{7.1}{\percent} less joint effort. In real-robot trials on the \SI{20}{\degree} slope of a Mars-analogue soil not seen in training, the rigid-terrain policy sank deeper than the RFT-trained ones, slipped downward and stalled once.
\end{abstract}

\begin{IEEEkeywords}
Legged robots, reinforcement learning, contact modeling, field robots, granular media.
\end{IEEEkeywords}

%% file: sections/introduction.tex
\section{Introduction}
\label{sec:intro}
\begin{figure*}[t]
\centering
\inclfig{\textwidth}{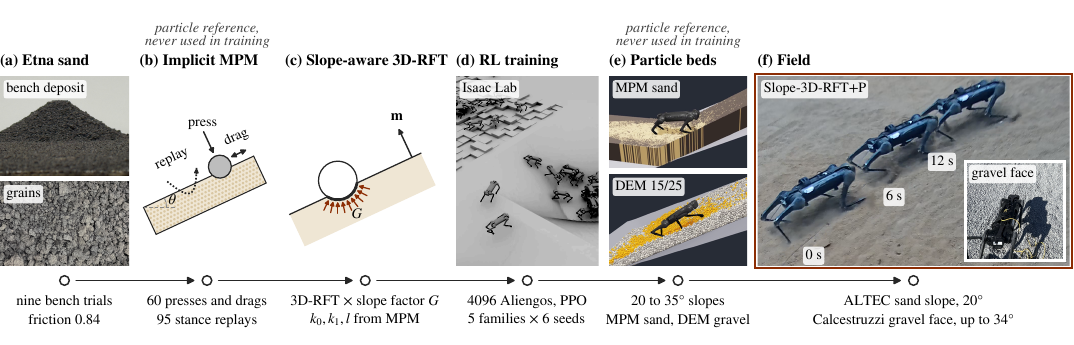}
\caption{The pipeline from material to field. (a) Bench calibration of Etna sand. (b) Implicit MPM reference.
(c) \Sloperft{} with slope factor $G$. (d) RL training. (e) Closed-loop tests on particle beds, moved
material in orange. (f) Our slope-aware policy with terrain penalties (\pslopepen{}) on the slope of the ALTEC MTS, with \fieldface{} in the inset.}
\label{fig:pipeline}
\end{figure*}

\IEEEPARstart{L}{egged} robots inevitably sink and slip on loose granular slopes, so a controller must account for it.
Learned locomotion policies have failed on such slopes. On Mt Etna, ANYmal's uphill commands
did not give enough forward speed to overcome slipping in fine sand~\cite{richter2026largescale}, and in a lunar
analogue facility, a reinforcement learning (RL) policy sank and slipped on a loose slope~\cite{fuhrer2026lunar}. Such policies
are trained on rigid terrain, whose contact may be soft, as in MuJoCo, but whose ground neither
sinks nor gives less support when it tilts.

A granular contact model for training must also run in thousands of parallel environments. Particle models such as the material
point method (MPM) and the discrete element method (DEM) simulate sinkage, slip and bed failure, but they are too
slow to run inside RL training~\cite{kamohara2026gmloco}. Resistive force theory (RFT) is fast to compute, as it sums local
stresses over the intruding surface~\cite{li2013terradynamics}, and Agarwal et al.~\cite{agarwal2023mechanistic} extended it to intruders of any shape in 3D (3D-RFT).
GM-Loco runs this 3D-RFT as a GPU kernel inside an RL
simulator and has trained a humanoid policy that walked on real level sand~\cite{kamohara2026gmloco}. Yet RFT was derived for dry, level and undisturbed
media, whereas a granular bed loses shear resistance as it is inclined~\cite{liao2026failure}. On a dry
cohesionless slope at an angle $\theta$, gravity alone loads planes parallel to the surface with a shear-to-normal stress ratio
of $\tan\theta$, so the bed fails when $\theta$ reaches its friction angle $\phi$~\cite{gdrmidi2004dense}. A foot on such a slope therefore
finds less support than on level ground, just as the soil under a footing on a slope fails at a lower load~\cite{meyerhof1957ultimate}. Derived for level beds, 3D-RFT ignores how close the bed is to failure.
On a slope, it therefore overstates the normal support and the traction of the bed (Sec.~\ref{sec:method}), so a
policy trained with it learns on ground that holds better than the real one.

In this work, we extend 3D-RFT~\cite{agarwal2023mechanistic} to slopes with an analytical directional slope model, which gives \emph{\sloperft{}}. A
reusable pipeline from material to field supports this work (Fig.~\ref{fig:pipeline}). We first characterise collected Etna sand on the bench, measuring its bulk density, angle of repose and column-collapse deposits, and calibrate its MPM model on these tests.
We then identify the slope model from MPM simulations, train our policies with \sloperft{} and test them in simulation on particle beds of sand and gravel.
Finally, we test them on the real robot in field trials at a gravel quarry and at the Mars Terrain Simulator (MTS) facility of ALTEC (Sec.~\ref{sec:field}).
To our knowledge, this is the first slope-aware
\mbox{3D-RFT}, and these are the first field trials of RFT-trained quadruped RL policies on granular slopes. Our main contributions are:
\begin{enumerate}
\item We propose \sloperft{}, which differs from 3D-RFT~\cite{agarwal2023mechanistic} in two ways. First, it takes the depth and reference direction of each foot element from a plane fitted to the terrain around the foot. Second, it scales each element stress by an
analytical directional slope model, whose three parameters we identify once from implicit-MPM simulations (Sec.~\ref{sec:method}).
\item We train quadruped RL policies with \sloperft{} and RFT-computed terrain penalties and compare them with rigid-terrain and \levelrft{} training on calibrated MPM sand and DEM gravel slopes in simulation (Secs.~\ref{sec:find1} and~\ref{sec:find2}).
\item We assess these policies on a real quadruped in field trials on two granular slopes, at a gravel quarry and at a Mars-analogue facility (Sec.~\ref{sec:find1field}).
\end{enumerate}

After the related work in Section~\ref{sec:related}, Section~\ref{sec:method} presents \sloperft{} with its identification and the terrain penalties, and Section~\ref{sec:sim} the calibrated sand, the test beds and the field sites. Section~\ref{sec:find1} compares training on rigid terrain with training in RFT, Section~\ref{sec:find2} compares \sloperft{} with \levelrft{}, and Section~\ref{sec:conclusion} concludes.

%% file: sections/related_work.tex
\section{Related Work}
\label{sec:related}

\textbf{RFT and its limits.} Agarwal et al.\ derived 3D-RFT from continuum
symmetries and a few MPM plate intrusions into level beds, with the medium entering through two bulk
properties~\cite{agarwal2023mechanistic}. Tilting a bed of glass beads, however, leaves its resistance to penetration normal to the surface
nearly unchanged but lowers its resistance to downslope shear~\cite{liao2026failure}. In the literature, the only measured slope weakening of RFT that we found scales the 2D
tangential stress by a linear factor obtained from downslope drags in glass beads up to \SI{15}{\degree}, which was used to choose the leg timing of a small
hexapod~\cite{zhao2026terraindependent}. Our slope model, in contrast, is 3D and depends on the drag direction and the depth.

\textbf{Granular contact in legged RL.} Choi et al.\ trained a quadruped on deformable terrain with a
granular cone model, since dynamic RFT with its speed-dependent inertial term was too
costly~\cite{choi2023learning}.
MILD uses a multi-element cone model for a biped~\cite{luo2026mild}. Guo et al.\ inject Bekker-type foot forces with
plastic yield into a rigid-terrain simulator and adapt a quadruped's gait online, improving its mobility on granular
terrain~\cite{guo2026terramechanics}. Unlike these models, our foot model keeps 3D-RFT and corrects it for the tilt of the bed. Few works use RFT in RL. The 3D-RFT of GM-Loco is
quasi-static and speed-independent, and its authors name slopes as future
work~\cite{kamohara2026gmloco}. Vyas trained a quadruped with RFT in the loop in simulation only, on undulating terrain kept to gentle slopes of unreported angle because the contact model broke down at steep angles, and corrected RFT for the tilt
by scaling the depth with its cosine, a factor not fitted to data and the same in every direction~\cite{vyas2026locomotion}.

%% file: sections/contact_models.tex
\section{Method}
\label{sec:method}

We build on the isotropic 3D-RFT of~\cite{agarwal2023mechanistic} and change it in two ways. First, each element takes its depth and
reference direction from a plane fitted to the terrain around the foot, not from the horizontal and gravity (Sec.~\ref{sec:frame}). Second, \sloperft{} scales every element stress by a directional slope factor
$G$ that we model analytically (Sec.~\ref{sec:slopefactor}) and identify from MPM (Sec.~\ref{sec:ident}).

\begin{figure*}[t]
\centering
\inclfig{\textwidth}{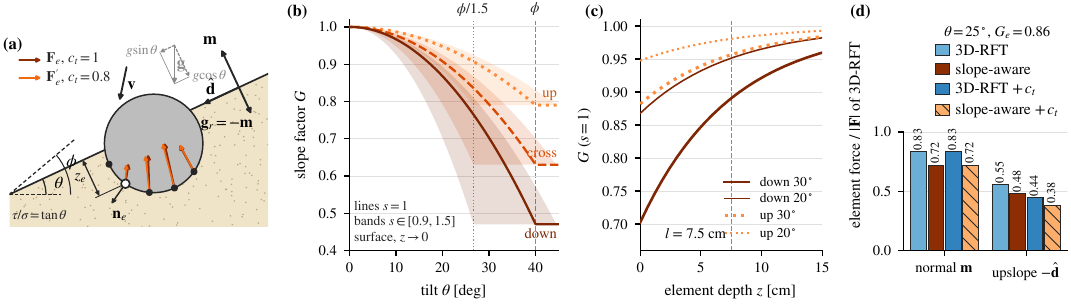}
\caption{The foot model. (a) Element forces on a foot sphere in a bed tilted by $\theta$, with the gravity split and the failure angle $\phi$. (b) Surface slope factor $G$
versus tilt for up-, cross- and downslope motion. (c) $G$ versus depth. (d) Normal and upslope force of the marked element relative to \levelrft{}, with and without the tangential scale $\ct$.}
\label{fig:model}
\end{figure*}

\subsection{3D-RFT in the Surface Frame}
\label{sec:frame}
We discretise each foot sphere into $N=200$ surface elements (Fig.~\ref{fig:model}a). Element $e$ has its centre at the world position $\mathbf x_e$,
an offset $\mathbf r_e$ from the foot origin at the sphere centre, an outward normal $\mathbf n_e$ and an area $A_e$. A plane
fitted by least squares to an elevation map of the simulated terrain around the foot, through the centroid $\mathbf p_0$ of the map points and with upward unit normal $\mathbf m$, approximates
the free surface, so the frame follows the local tilt. The reference direction is
$\mathbf g_r=-\mathbf m$, and the element depth is $z_e=(\mathbf p_0-\mathbf x_e)\cdot\mathbf m$. An element with
velocity $\mathbf v_e$ and direction $\hat{\mathbf v}_e$ contributes when $z_e>0$ and
$\mathbf n_e\cdot\hat{\mathbf v}_e\ge0$. In the isotropic form of~\cite{agarwal2023mechanistic},
\begin{equation}
\begin{split}
\boldsymbol\alpha_\mathrm{gen}&=f_1(\mathbf p)\,\mathbf n'+f_2(\mathbf p)\,\hat{\mathbf v}+f_3(\mathbf p)\,\mathbf g_r,\\
\mathbf p&=(\mathbf g_r\cdot\hat{\mathbf v},\,\mathbf g_r\cdot\mathbf n',\,\mathbf n'\cdot\hat{\mathbf v}),
\end{split}
\label{eq:alpha}
\end{equation}
where $\mathbf n'=\pm\mathbf n_e$ faces into the bed and $f_{1,2,3}$ are the cubic fits in Table S3 of the supplementary material of~\cite{agarwal2023mechanistic}. We keep the
normal part $\boldsymbol\alpha_n$ and cap the tangential part $\boldsymbol\alpha_t$ by the foot-sand friction $\mu_s$,
so that $\boldsymbol\alpha=\boldsymbol\alpha_n+\min(\mu_s|\boldsymbol\alpha_n|/|\boldsymbol\alpha_t|,1)\,
\boldsymbol\alpha_t$. The element force is
\begin{equation}
\mathbf F_e=\xi\,z_e A_e\,\eta_e\,G_e\,\boldsymbol\alpha,\qquad
\xi=\rho_b\,g\,(894\mu^3-386\mu^2+89\mu),
\label{eq:force}
\end{equation}
where $\mu=\mu_\mathrm{int}$ is the internal friction, $\rho_b$ the bulk density and $G_e$ the slope factor of
Sec.~\ref{sec:slopefactor}. As the direction of the element velocity is undefined at rest, $\eta_e=\min(|\mathbf v_e|/v_\epsilon,1)$ with $v_\epsilon=\SI{1}{mm/s}$. A tensile element gets no
force. The foot wrench sums $\mathbf F_e$ and $\mathbf r_e\times\mathbf F_e$, and $G_e=1$ gives \levelrft{}.
A Warp\footnote{\url{https://github.com/NVIDIA/warp}} kernel computes all feet on the GPU every \SI{2.5}{ms}.

\subsection{Directional Slope Factor}
\label{sec:slopefactor}
Let $\theta=\arccos(-\mathbf m\cdot\hat{\mathbf g})$ be the local tilt, $\hat{\mathbf d}$ the unit downslope
direction in the plane and $\phi=\arctan\mu_\mathrm{int}$ the failure angle, the tilt at which a dry cohesionless bed starts to
slide under its own weight. For dry sand, $\phi$ is close to the angle of repose (Sec.~\ref{sec:etna}). In MPM, a tilted bed gives a stance foot
less normal support and traction (Sec.~\ref{sec:ident}), so the slope factor scales the element
stress, normal and tangential:
\begin{equation}
G_e=\max\!\Big(0,\;1-\big(k_0+k_1\,\hat{\mathbf v}_e\cdot\hat{\mathbf d}\big)\,e^{-z_e/l}
\min\!\big(s\,\theta/\phi,\,1\big)^2\Big).
\label{eq:slope}
\end{equation}
The strength $s$ scales the tilt at which the weakening saturates. For $s=1$, $s\theta/\phi$ reaches 1 where gravity alone uses the full frictional
strength of the bed~\cite{gdrmidi2004dense}, and the square keeps $G$ near 1 on gentle slopes. The cap at $s\theta=\phi$ marks the onset of bed failure,
beyond which the bed flows and a quasi-static model cannot follow. The term $k_0$ weakens every direction of motion alike,
consistent with the lower bearing capacity of footings on slopes~\cite{meyerhof1957ultimate}. Pushed normal to a tilted bed of loose glass beads, a small disk kept its resistance~\cite{liao2026failure}, but in MPM and in bearing-capacity theory~\cite{meyerhof1957ultimate}, a slope gives less normal support. The term $k_1$ weakens
downslope motion ($\hat{\mathbf v}_e\cdot\hat{\mathbf d}>0$) most, as a push toward the free face adds to the shear
from gravity, and upslope motion least. The weakening fades with depth over $l$, since a slope reduces the support of the bed most at the
surface, and less as the foot sinks deeper~\cite{meyerhof1957ultimate}. Figs.~\ref{fig:model}b and~\ref{fig:model}c
show $G$ at $\mu_\mathrm{int}=0.84$ ($\phi\approx\SI{40}{\degree}$) against tilt and depth.

\subsection{Identification and Accuracy Relative to MPM}
\label{sec:ident}
We identify $G$ from MPM and score the models against it. All reference data come from implicit MPM simulations that we performed (Sec.~\ref{sec:sim}). In them, a kinematic sphere foot
follows a prescribed path. The data comprise tilted presses and \mbox{down-,} cross- and upslope drags of the foot of
\pegasus{} in 46 runs at \SI{5}{\degree} to \SI{30}{\degree} and $\mu_\mathrm{int}=0.84$, 0.60 and 0.36, and of the Unitree Go2 foot in 14
runs at 10 to \SI{30}{\degree} and $\mu_\mathrm{int}=0.84$. They also include 95 stance foot paths of trot policies of both robots on 10 to \SI{30}{\degree}
slopes, replayed tilted and untilted. The terms of the fit are the quasi-static tilted-to-level force ratios and, per stance, the
impulses $J_z$ and $J_x$, each relative to the stance's untilted \levelrft{} ratio. The impulses are the time integrals of the bed-normal and upslope foot force. We identify
$k_0=0.37$, \mbox{$k_1=0.16$} and $l=\SI{0.075}{m}$ once, with $s=1$, by minimising the mean $\chi^2$ per term,
\begin{equation}
\textstyle\chi^2=\frac{1}{M}\sum_{j=1}^{M}\big((\ln r_j-\ln r_j^\mathrm{MPM})/\sigma_j\big)^2,
\label{eq:chi2}
\end{equation}
where $r_j$ and $r_j^\mathrm{MPM}$ are the ratios of term $j$ in the model and in MPM and $\sigma_j$ is its noise.

We score each model by the same $\chi^2$ (Table~\ref{tab:accuracy}), for which 1 is the noise level. \Sloperft{} lowers the error of \levelrft{} 2.3 times
on the two robots of the identification data and 2.2 times on 60 slope stances of the held-out Aliengo. The Aliengo score has 180 terms, three per stance: $J_z$ and $J_x$ tilted and $J_x$ untilted. The upslope
impulse of the 20 stances on the \SI{10}{\degree} slope, at a mean local tilt of \SI{10.5}{\degree}, limits this gain. In MPM, it is below
\SI{10}{\percent} of the normal impulse in 6 of these stances, so a model's ratio to it is close to
undefined. Without these 20 terms, \sloperft{} lowers the error 3.2 times.

In $J_z$, \sloperft{} stays within \SI{5}{\percent} of MPM at every slope, while \levelrft{} overestimates it by 2 to
\SI{21}{\percent}. In $J_x$, it keeps part of the excess that RFT has even on level ground. A bed-tangential force scale
$\ct=0.8$ removes this excess and makes \levelct{} and \slopect{} still more accurate on the Aliengo (Table~\ref{tab:accuracy}). However,
$\ct$ cancels in every tilted-to-level force ratio. It therefore does not model an effect of the slope. Policies trained with
$\ct$ also climbed worse on steep sand. Slope-aware ones reached the top of a \SI{41}{\degree} MPM sand slope in 1 of 6
seeds with $\ct$ and in 5 of 6 without it, so we keep $\ct=1$. Fig.~\ref{fig:model}d compares the four models on the marked
element of Fig.~\ref{fig:model}a at \SI{25}{\degree} ($G_e=0.86$).

Without re-identification, \sloperft{} also lowers the error of \levelrft{} on two foot shapes outside the
identification data, a square pyramid and a flat plate the size of a quadruped's foot sole, pressed and dragged in 70 MPM
runs on beds tilted by 0 to \SI{30}{\degree} (Table~\ref{tab:accuracy}). The pyramid reaches the noise level at 10 and
\SI{20}{\degree}. The plate keeps most of its error in downslope drags. At \SI{30}{\degree} and \SI{3}{cm} depth, MPM weakens its downslope drag force to \SI{31}{\percent} of
the level force, but \sloperft{} only to \SI{79}{\percent}.

\begin{table}[t]
\caption{Contact-model error relative to MPM, as the mean $\chi^2$ per term (1 is the noise level), on the
identification robots, the held-out Aliengo and two held-out foot shapes.}
\label{tab:accuracy}
\centering
\footnotesize
\setlength{\tabcolsep}{2.6pt}
\begin{tabular}{@{}lcccccc@{}}
\toprule
Model & \pegasuslabel & Go2 & Both & Aliengo & Plate & Pyramid \\
\midrule
\levelrft & 7.39 & 9.03 & 8.30 & 12.03 & 26.54 & 74.22 \\
\sloperft{} (ours) & 2.36 & 4.67 & 3.64 & 5.41 & 15.96 & 2.87 \\
\levelct{} & 5.50 & 3.23 & 4.24 & 3.60 & 26.54 & 74.22 \\
\slopect{} & 0.85 & 0.73 & 0.78 & 2.65 & 15.96 & 2.87 \\
\bottomrule
\end{tabular}
\end{table}

%% file: sections/policy_learning.tex
\subsection{Terrain-Interaction Penalties}
\label{sec:penalties}
As RFT also computes what each foot does to the bed, the training reward can penalise these interactions directly. Rigid-terrain training can penalise only foot slip, as its ground neither sinks nor moves, and RFT-trained policies deployed on real hardware so far use standard rewards without these penalties. We add four terms,
computed from the RFT state of each physics step and averaged over the policy step. A stance mask $\delta_i$
selects foot $i$ when its normal RFT force exceeds \SI{10}{\percent} of a quarter of the weight. Foot slip
$\sum_i\delta_i\lVert\mathbf v_{t,i}\rVert$, in m/s, is the speed of the stance feet along the bed plane. Sinkage
$\sum_i\delta_i\max(0,d_i-\SI{3}{cm})$, in m, sums the foot depth $d_i$ beyond a free band of \SI{3}{cm}, about the foot radius, so that
shallow sinkage costs nothing. Bed power $\sum_i\max(0,-\mathbf F_i\cdot\mathbf v_i)/(mg)$, in m/s, is the power the feet put into the
sand, divided by the robot weight $mg$. Integrated over an episode, it gives the work done on the sand per unit weight. Downslope push
$\sum_i\delta_i d_i\max(0,\mathbf v_i\cdot\hat{\mathbf d})$, in m$^2$/s, multiplies the depth of each stance foot by its
downslope speed. It approximates the sand that the feet drag downslope per second, per unit foot width. The weights of foot slip, sinkage, bed power and downslope push are $-0.22$, $-0.65$, $-0.35$ and $-5.5$
for both \levelrft{} and \sloperft{}. We set each term to cost about \SI{6}{\percent} of the
velocity-tracking reward on sand for policies trained without the penalties, which keeps velocity tracking
the main objective.

\subsection{Training}
\label{sec:training}
We train a Unitree Aliengo, with a model mass of \SI{24.7}{kg} and foot spheres of radius \SI{26.5}{mm}, in Isaac
Lab~\cite{mittal2025isaaclab} with Newton MuJoCo-Warp physics~\cite{newtonphysics2026newton}
with a \SI{2.5}{ms} discretization step. The blind policy observes base velocities, projected gravity, the command, joint states, its last
action and a gait clock over 5 steps. Its base velocity comes from a concurrent state estimator~\cite{ji2022concurrent} trained alongside it. It outputs position targets for proportional-derivative (PD) control of the 12 joints at \SI{50}{Hz}.
Besides standard rewards for velocity tracking, the gait clock and
regularisation, every policy has a touchdown-speed penalty and an air-time reward. We anchor the
commands to a heading so that a policy cannot earn tracking reward by turning across the slope instead of climbing it. The curriculum has 10 levels
of \SI{8}{m} tiles, half with pyramid and inverted-pyramid slopes from 0 to \SI{40}{\degree} and the rest with boxes, rough ground, stairs
and flat ground. On flat and slope tiles, an environment gets a \SI{0.30}{m} sand layer with probability 0.6 at each
reset, and its forces come from the foot model of the policy being trained. The layer's internal friction, density, packing and
foot-sand friction are randomised as in~\cite{kamohara2026gmloco}, and for \sloperft{}, each environment also draws the
strength $s$ of~\eqref{eq:slope} from $U(0.9,1.5)$. We train with
proximal policy optimization (PPO)~\cite{schulman2017proximal} from rsl\_rl on 4096 environments with $3\times128$ exponential linear unit (ELU)
networks.

For an ablation study, we train five policy families that differ only in the foot model in training and in the terrain penalties. \pconv{} is
conventional RL on rigid terrain~\cite{rudin2022learning}, trained in the same way with rigid contact on every tile. \plevel{} and \pslopeonly{} are named after the foot model they train with, \levelrft{} and \sloperft{}, and \plevelpen{} and
\pslopepen{} add the terrain penalties (+P) of Sec.~\ref{sec:penalties}. We call the last four families RFT-trained. Each family
has six training seeds, with all else equal within a seed. Per seed, every policy starts from a shared
rigid-terrain base of 3000 PPO iterations. It then trains with the foot model of its family for 3000 iterations with
heading anchoring and the curriculum, 2000 with the estimator and 1000, still with it, in a robustness stage with a
wider stance and an action-rate penalty, for a steadier, smoother gait on hardware. The robot runs the seed-0 policies, the first seed of each family, chosen for the field before the other five were trained.

%% file: sections/material.tex
\section{Calibration Pipeline, Test Beds and Field Trials}
\label{sec:sim}

Our calibration pipeline (Fig.~\ref{fig:pipeline}) also builds particle beds for validation, with implicit MPM for
sand and DEM for gravel. These simulators contain no contact model of Sec.~\ref{sec:method} and never enter training, so they judge both the models and the policies.
They are, however, far slower than training. A PPO iteration simulates \SI{0.48}{s} for each of 4096 robots in \SI{1.6}{s} of wall time
on an RTX PRO 6000, whereas one robot on the MPM bed needs a median \SI{560}{s} of wall time per simulated second, five to six orders of magnitude
slower.

\begin{figure}[t]
\centering
\inclfig{\columnwidth}{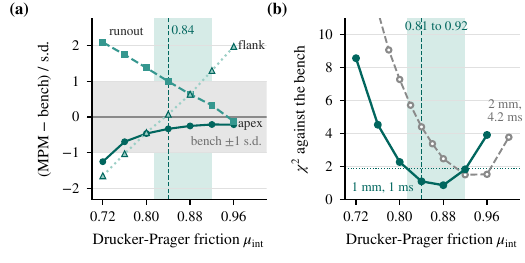}
\caption{Etna sand calibration. (a) Deviation of the MPM deposit's apex height, runout radius and mid-flank angle from
the bench mean, in bench standard deviations. (b) Their summed $\chi^2$, shaded within 1 of its minimum. The dashed
line marks the friction used.}
\label{fig:material}
\end{figure}

\subsection{Etna Sand in MPM}
\label{sec:etna}
We use sieved volcanic sand from Mt Etna with a bulk density of \SI{1190}{kg/m^3}. Nine bench column
collapses~\cite{lube2004axisymmetric} (\SI{60}{mm} bore, \SI{24}{mm} fill) leave deposits with apex height $23.3\pm1.0$\,mm, runout radius
$42.6\pm1.4$\,mm and mid-flank angle $30\pm\SI{2}{\degree}$. We model the sand in Newton's sparse implicit
MPM~\cite{newtonphysics2026newton} as a cohesionless Drucker-Prager rigid-plastic material and calibrate its friction
to the three deposit measures on a converged \SI{1}{mm} grid with a \SI{1}{ms} step. Fig.~\ref{fig:material} compares
the MPM deposits with the test bench. The summed $\chi^2$ is within 1 of its minimum for $\mu_\mathrm{int}$ from 0.81 to 0.92 (best
0.88). Within this range, every MPM bed of Etna sand uses 0.84, the tangent of the angle of repose of
$40\pm\SI{2}{\degree}$ that we measured on heaps of the sand poured from a funnel.

We then built a slope environment of this sand for the closed-loop tests. Its bed is \SI{0.30}{m} of
sand over the rigid course of Sec.~\ref{sec:episodes}, \SI{3.9}{m} along the climb and \SI{1.1}{m} wide, in \SI{12}{mm} voxels ($5.98$\,M
particles). The foot spheres drive kinematic colliders whose impulses act on the feet.

\subsection{DEM Gravel Bed of the Quarry Slope}
For crushed stone of 15 to \SI{25}{mm}, the class of the gravel at the quarry (Sec.~\ref{sec:field}), no continuum model applies
at the scale of a foot sphere of \SI{53}{mm} diameter. We therefore implement a soft-sphere DEM in Warp with
spring-dashpot contacts, Coulomb friction and a rolling resistance~\cite{ai2011assessment}.

The simulated gravel slope uses the same course as the MPM sand bed. Its bed is a \SI{0.15}{m} layer of
46\,479 stones over a fixed layer on the rigid course, \SI{2.75}{m} along the climb and \SI{1.8}{m} wide. The stones are spheres of 16 to \SI{32}{mm}, a standard sieve class close to the quarry's 15 to \SI{25}{mm}, with density
\SI{2650}{kg/m^3}, friction 0.73 and $\mu_r=0.5$ for angularity, and their heaps stand at \SI{37.3}{\degree}.

\begin{figure*}[t]
\centering
\inclfig{\textwidth}{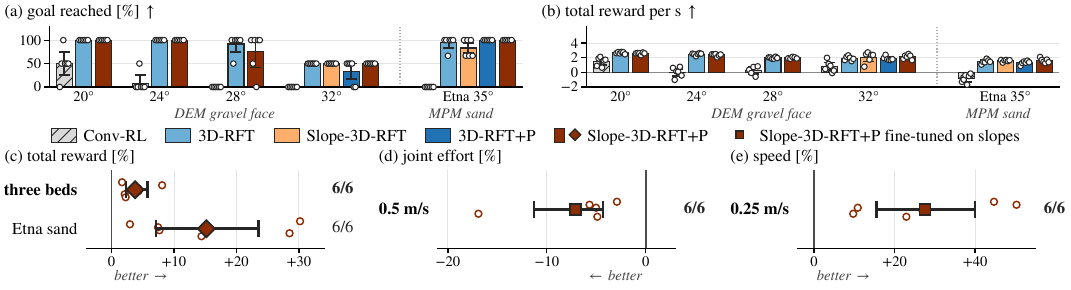}
\caption{Simulation benchmark. (a) Goal reached and (b) total reward of the five families on the DEM gravel face at 20
to \SI{32}{\degree} and on MPM Etna sand at \SI{35}{\degree}. Bars are six-seed means with
\SI{95}{\percent} bootstrap intervals. (c) to (e) Per-seed paired differences in tests with analysis rules fixed in advance.}
\label{fig:bench}
\end{figure*}

\subsection{Episodes and Comparisons}
\label{sec:episodes}
Each policy, with its estimator, drives one robot on a particle bed laid over a course shaped like the inverted-pyramid
tiles of training, a flat platform from which four faces rise. The robot starts on the platform or low on a face and climbs it. The face
starts at $x=\SI{1.73}{m}$ and the goal is at $x=\SI{3.0}{m}$, a horizontal distance of \SI{1.27}{m} up the face from its bottom. In place of the
operator's steering in the field (Sec.~\ref{sec:field}), two holds correct the commands. A heading hold turns the robot back to face straight up the slope, and on
MPM, a lateral hold keeps it on the bed. On MPM, the robot walks uphill at \SI{0.5}{m/s} for at most \SI{12}{s}. On
DEM, each episode starts with the robot spawned nose-up just above the flat ground at the bottom of the face, from where it drops onto it, which we call the release drop. It stands still until
\SI{2}{s} and then walks uphill at \SI{0.3}{m/s}, for \SI{22}{s} in all. A fall in the release drop counts against the goals in Fig.~\ref{fig:bench}a, but as it is not a
climbing failure, it is left out of the other measures. Fig.~\ref{fig:bench} summarises the benchmark, with two episodes per seed on the gravel face
and three on Etna sand. A family
fails at an angle when it reaches the goal in at most 2 of 12 episodes. Each episode draws
the robot's randomised properties, its mass included, from the training ranges with its own random seed. The total reward of an episode, per second, sums all training reward terms except
the terrain penalties, which three families never saw. Joint effort is the time mean of $\sum\tau^2$ over the 12 joints, as in the field trials (Sec.~\ref{sec:field}). The cost of
transport is the absolute mechanical work of the joints during the climb, divided by the robot mass and the distance climbed.

One training seed can be lucky, so we compare two families seed by seed, as within a seed they differ only in the foot model and the terrain penalties. We report the mean difference over the six
seeds, its \SI{95}{\percent} bootstrap interval in brackets and the number of seeds that agree.
A difference counts when its interval excludes zero and at least 5 of the 6 seeds agree.
Results outside this rule, single episodes and the field trials are descriptive, reported without a statistical claim.

\subsection{Field Trials}
\label{sec:field}
\textbf{Gravel slope.} In a preliminary trial, we tested the Aliengo on a slope of angular crushed limestone of 15 to \SI{25}{mm}
at \calc{}, where the
plane under the robot's feet measured 17.8 to \SI{33.7}{\degree}. We ran three seed-0 policies in eight runs. They were \pconv{} and
two earlier \levelrft{} policies, a trot trained without the final robustness stage (Sec.~\ref{sec:training}) and a slow trot.

\textbf{Mars-analogue slope.} We then tested the seed-0 policies of the five families (Sec.~\ref{sec:training}) at the
MTS of ALTEC S.p.A., Turin,
Italy\footnote{The Mars Terrain Simulator (MTS) was developed for the European Space Agency ExoMars program, under Thales Alenia Space Italy
contract.}, a facility for testing landers and rovers. Its soil covers a flat area and a tilting platform, set to
\SI{20}{\degree} in our trials. The facility lists the soil as cohesive (7 to \SI{11.5}{kPa}), with a friction angle of 37 to
\SI{42}{\degree}, grains of 0.01 to \SI{10}{mm} and a density of \SI{1250}{kg/m^3}, and the policies never saw it in training. Each policy crossed
about \SI{4.9}{m} of flat sand four times. \pconv{}, \plevel{}, \pslopeonly{} and \pslopepen{} then climbed the
\SI{20}{\degree} slope twice, up about \SI{6.5}{m} of an \SI{8.0}{m} straight course and back down. We
commanded forward speed and steering remotely, uphill at \SI{0.4}{m/s} for \SI{86}{\percent} of the time and
otherwise at 0.1 to \SI{0.6}{m/s}. We steered only to correct drift from the line between fixed start and end points.
From the robot's logs, we measure the share of each climb with a steering command, the inertial measurement unit (IMU) heading, the root mean square (RMS)
roll and pitch rates, the joint effort from measured torques and a stall signal, raised when the \SI{1}{s} mean estimated speed stays below \SI{0.10}{m/s} under a command of at least \SI{0.3}{m/s}. As the estimator overestimates uphill progress on this slope,
we take climb distances from the measured course length.

%% file: sections/finding_contact.tex
\section{Rigid Terrain Against RFT on Loose Slopes}
\label{sec:find1}

This section compares \pconv{} with the RFT-trained families on loose slopes, in simulation on the DEM gravel face and on steeper gravel and sand beds, and in the field on the quarry's gravel slope and the Mars-analogue slope at ALTEC.

\input{figures/fig_sim_snapshots_text}
\begin{figure}[t]
\centering
\inclfig{\columnwidth}{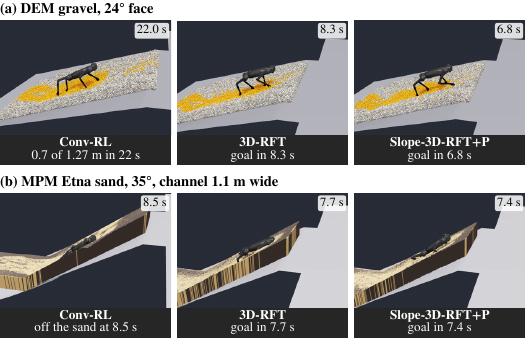}
\caption{Closed-loop episodes of the seed-0 policies, each at its goal or episode end. (a) DEM gravel on the
\SI{24}{\degree} face. \simsandcaption{} Moved stones are orange and moved sand light tan.}
\label{fig:sim}
\end{figure}

\subsection{Simulation}
\label{sec:find1sim}
\textbf{DEM gravel face.} In Fig.~\ref{fig:bench}a, every RFT-trained family reached the goal more often than \pconv{} on
the face at 24 to \SI{32}{\degree}. Over
the angle sweep and its replication on new stone arrangements, \pconv{} reached the goal in 1 of 12 episodes at
\SI{24}{\degree} and in none of 12 at \SI{28}{\degree}, so it fails at both angles. At \SI{20}{\degree},
\pconv{} reached the goal in 6 of 12 episodes, with 1 and 5 of 6 on the two stone arrangements, so \SI{20}{\degree} is marginal.
At \SI{24}{\degree}, \plevel{} and \pslopepen{} reached the goal in 12 of 12 episodes. At \SI{28}{\degree}, \plevel{} reached it in 11 of 12 and \pslopepen{} in 9 of 12, and all three misses of \pslopepen{} were falls in the release drop at the start of the episode, before it began to walk. Fig.~\ref{fig:sim}a shows the seed-0
episodes at \SI{24}{\degree}. \plevel{} and \pslopepen{} reached the goal in 8.3 and \SI{6.8}{s}, but \pconv{} had
covered only 0.7 of the \SI{1.27}{m} between the bottom of the face and the goal when its \SI{22}{s} episode ended. On progress up the face, our second measure, the clearest difference in Fig.~\ref{fig:bench}a is at \SI{24}{\degree}, where, with the replication added, \plevel{} and \pslopepen{} got farther than \pconv{} in 6 of 6 seeds. In episodes without a fall in the release drop, \pconv{}
slipped more, sank deeper and had a higher cost of transport than the RFT-trained families at every angle. Its foot slip was
0.63 to \SI{0.73}{m/s}, the median sinkage of its loaded feet 4.4 to \SI{5.8}{cm} and its cost of transport 1.5 to 2.5 times
theirs, against 0.54 to \SI{0.67}{m/s} and 3.8 to \SI{4.9}{cm} for the RFT-trained families.

\textbf{Steeper beds.} \pconv{} reached 0 of 48 goals over three steeper beds, the gravel face at 32 and \SI{35}{\degree} and the MPM sand. The RFT-trained families reached goals on two
of them. At \SI{32}{\degree}, every RFT-trained family reached the top of the face, \plevel{}, \pslopeonly{} and \pslopepen{} in 6 of 12 and \plevelpen{} in 4 of 12. At \SI{35}{\degree}, no
policy reached it in 18 episodes per family, but \pslopepen{} did in 2 of 12 episodes of the reward test
(Sec.~\ref{sec:find2sim}). On the calibrated MPM sand at \SI{35}{\degree} (descriptive), \pconv{} reached the goal in
none of 18 episodes, \plevel{} in 17 and \pslopepen{} in 18. \plevel{} earns more total reward than
\pconv{} on this sand and on the \SI{32}{\degree} face, with both intervals above zero and in 6 of 6 seeds each (Fig.~\ref{fig:bench}b).\simrefchannel{}

\begin{figure*}[t]
\centering
\inclfig{\textwidth}{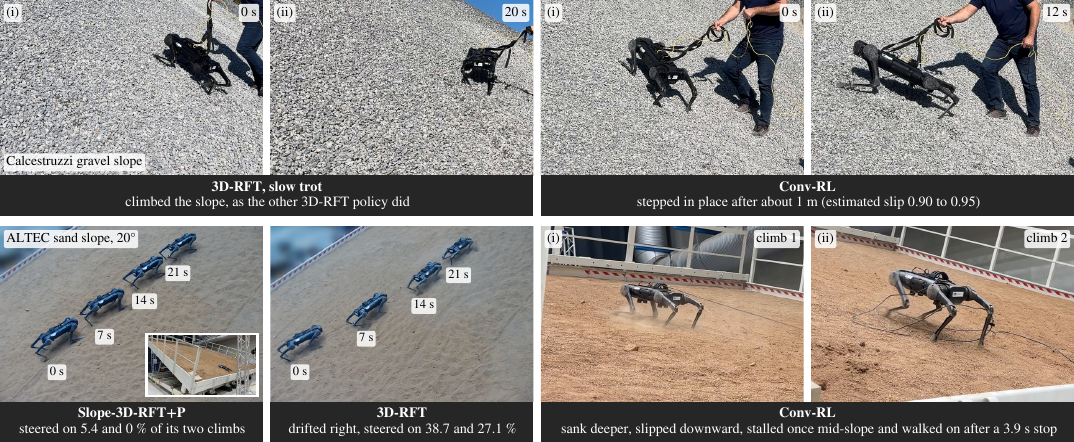}
\caption{Field trials of the seed-0 policies on \fieldface{} (top) and the \SI{20}{\degree}
Mars-analogue sand slope at ALTEC (bottom). \pslopepen{} and \plevel{} are shown as fixed-camera composites of their first climbs. The inset
shows the tilted platform from its side.}
\label{fig:field}
\end{figure*}

\subsection{Field}
\label{sec:find1field}
\textbf{Gravel slope (preliminary).} Both earlier \levelrft{} policies climbed the slope, whose inclination under the feet varied between 17.8 and \SI{33.7}{\degree} along the climb, but \pconv{} got stuck (Fig.~\ref{fig:field},
top). In one of its two runs, it stepped in place and made no progress after about \SI{1}{m} (its estimated slip ratio, the share of the commanded speed lost, was
0.90 to 0.95 there). In the other, it fell in a fast turn that we commanded on the slope. The only fall of a \levelrft{} policy, by the slow trot, also
began in such a turn. Fig.~\ref{fig:field} (top) shows the \levelrft{} slow trot climbing in two frames
\SI{20}{s} apart and \pconv{} stepping in place in two frames \SI{12}{s} apart.

\textbf{Mars-analogue slope.} In Fig.~\ref{fig:field} (bottom), \pconv{} is shown from the
side on its first (i) and second (ii) climbs. Unlike at the quarry, it climbed this slope with little steering, during
\SI{4}{\percent} of its first climb and none of its second (Fig.~\ref{fig:fieldseries}a), and its descent was smooth. However, we observed that it sank deeper than the
RFT-trained policies, slipped downward while walking and stalled once mid-slope (Fig.~\ref{fig:field}, bottom right). The robot's log files record one stall signal, \SI{0.5}{s} in total, in its first climb. A \SI{3.9}{s} stop followed before we
restarted the robot.

%% file: figures/fig_sim_snapshots_text.tex
\newcommand{\simsandcaption}{(b) MPM Etna sand at \SI{35}{\degree} in a channel \SI{1.1}{m} wide.}
\newcommand{\simrefchannel}{ Fig.~\ref{fig:sim}b shows the seed-0 episodes on this sand, in a channel between frictionless side walls, where an episode ends when a foot steps off the edge of the sand bed. In these episodes, \plevel{} and \pslopepen{} reached the goal in 7.7 and \SI{7.4}{s}. \pconv{} stepped off the sand bed after \SI{8.5}{s}, \SI{0.5}{m} short of the goal, in its second episode on this bed.}
\newcommand{\simrefopenbed}{}

%% file: sections/finding_slope.tex
\section{Slope-Aware 3D-RFT Against 3D-RFT}
\label{sec:find2}

\Sloperft{} improves on \levelrft{} on MPM sand but not on the DEM gravel face,
where \plevel{} and \pslopepen{} climbed equally far at every angle (Sec.~\ref{sec:find1sim}).

\subsection{Simulation}
\label{sec:find2sim}
We fixed the analysis rules before the tests of total reward, joint effort and
speed. Figs.~\ref{fig:bench}c to~\ref{fig:bench}e compare the policies of \sloperft{} with those of \levelrft{} trained the same way,
as deployed (c) and fine-tuned on slopes (d, e). Each dot is one seed's difference in percent of the
mean of the \levelrft{} policies. The panels give the mean difference, its interval and the seed count, with the primary
measure of each test in bold.

\textbf{Total reward of \pslopepen{} and \plevelpen{}.} \pslopepen{} earns a higher total reward than \plevelpen{}.
Over 72 new episodes on MPM sand at \SI{35}{\degree} and the gravel face at 32 and
\SI{35}{\degree}, the gain is $+3.8$\,\% [$+2.3$, $+5.8$] of the mean of \plevelpen{}, in 6 of 6 seeds, with no falls after the start.
The gain comes from the Etna sand bed, which
Fig.~\ref{fig:bench}c adds as its lower row. There, it is $+15.2$\,\%
[$+7.2$, $+23.5$] (6 of 6). Over the six seeds, the total reward per second on Etna sand is $2.43 \pm 0.14$ for \pslopepen{} and $2.11 \pm 0.24$ for \plevelpen{} (mean $\pm$ std). The two gravel beds together show no gain ($-2.2$\,\%, higher in 2 of 6). The \SI{32}{\degree} face
gives $+4.8$\,\% (5 of 6, interval across zero) and the \SI{35}{\degree} face $-9.8$\,\% (1 of 6). Joint effort, the
secondary measure, shows no consistent difference for this pair.

\textbf{Joint effort on the slope.} The fine-tuned policies of both models in this test started from policies trained like \plevelpen{} and
\pslopepen{} but on 25 to \SI{40}{\degree} slopes, then trained 2000 more iterations on slope tiles of 25 to
\SI{42}{\degree} only, where the slope factor acts. In both stages, every slope tile had sand, each episode started on the face,
the randomised sand properties scaled the RFT stresses to 0.51 to 1.6 times those of Etna sand and the terrain penalties were on. In the second stage, the slope-aware policies use a depth
decay of $l=\SI{0.35}{m}$ instead of the identified \SI{0.075}{m}, refitted to the support loss of the feet on the \SI{35}{\degree} MPM sand face, which
the identified value underestimates. The refit raises the error on the identification data by \SI{9}{\percent}. Climbing the \SI{35}{\degree} Etna sand at \SI{0.5}{m/s}, the slope-aware policies use \SI{7.1}{\percent} less joint
effort [4.3, 11.3], in 6 of 6 seeds (Fig.~\ref{fig:bench}d). They
climb as far, without falls. Per metre climbed, the saving is \SI{13.5}{\percent} (6 of 6). The cost of transport changes
by $-8.6$\,\% [$-14.2$, $-3.2$] and the foot slip by $-0.024$\,m/s [$-0.038$, $-0.008$], each in 5 of 6. In a flat-sand control at
\SI{0.25}{m/s} (descriptive), the effort difference is not consistent (3 of 6 seeds), while the saving on the slope at this speed
exceeds that on flat sand in 6 of 6.

\textbf{Speed.} The slope-aware policies are not slower in simulation. At \SI{0.25}{m/s} on \SI{35}{\degree} Etna
sand, the fine-tuned ones climbed at 0.166 instead of \SI{0.130}{m/s} ($+0.036$\,m/s [$+0.020$, $+0.052$],
6 of 6, Fig.~\ref{fig:bench}e). Their cost of transport changed by $-17.6$\,\% [$-25.8$, $-10.4$] (6 of 6). They are, however, also
faster on flat sand ($+0.042$\,m/s [$+0.011$, $+0.074$], 4 of 6). At \SI{0.5}{m/s} on the slope, the gap is $+0.021$\,m/s [$+0.007$,
$+0.030$] (5 of 6).

\textbf{Overall quality.} An exploratory scorecard rates both slope-aware policies above \plevel{}. It compares
reliability, heading control (steering in the field), smoothness, terrain disturbance, effort and foot slip
over 240 earlier particle episodes, the 72 episodes of the reward test and the ALTEC field logs. A policy rates above
another when it is better on at least one of these criteria and worse on none, each judged by the rule of
Sec.~\ref{sec:episodes} in simulation and by every trial in the field. Over the Etna sand and gravel beds, \pslopepen{} has
fewer stalls than \plevel{} ($-0.53$ per episode [$-0.78$, $-0.31$], 6 of 6 seeds). It also sinks less under load ($-0.38$\,cm
[$-0.61$, $-0.12$]), uses less joint effort and slips less ($-0.064$\,m/s [$-0.111$, $-0.026$]), each in 5 of 6 seeds.
\pslopeonly{} has fewer stalls (5 of 6) and
less foot slip on these beds. On MPM sand, the penalties alone cut the foot slip of \plevel{} and \pslopeonly{} by about \SI{7}{\percent} and their sinkage under load by 5 and \SI{7}{\percent}, in 5 or 6 of 6 seeds, but not on the \SI{32}{\degree} gravel face. This costs \plevelpen{} \SI{9.9}{\percent} of its total reward on sand but costs \pslopepen{} nothing. On these criteria in simulation, \pslopepen{} and \plevelpen{} do not differ over the combined slope beds, as the
first is better on sand and the second on the \SI{35}{\degree} gravel face.

\subsection{Field}
\label{sec:find2field}
\begin{figure}[t]
\centering
\inclfig{\columnwidth}{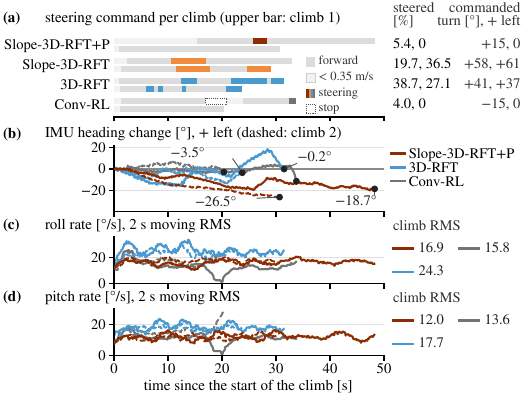}
\caption{Climbs of the ALTEC slope from the robot's logs, on a shared time axis from the climb start. (a) Forward command in grey, lighter below \SI{0.35}{m/s}, and steering in the policy colour, dotted during the stop of \pconv{}. (b) IMU heading, dots at the climb ends. (c), (d) Roll and
pitch rates, RMS over \SI{2}{s}.}
\label{fig:fieldseries}
\end{figure}
\textbf{Mars-analogue slope.} We recorded \pslopepen{} on video, and Fig.~\ref{fig:pipeline}f shows its second climb. We steered it during
\SI{5.4}{\percent} of its first climb and none of its second. \pslopeonly{} and \plevel{} drifted right, and we steered them left
during 20 to \SI{39}{\percent} of their climbs, \plevel{} during 38.7 and \SI{27.1}{\percent}. In Fig.~\ref{fig:field} (bottom), the composites of \pslopepen{} and \plevel{} have four frames each of the facility's fixed camera,
labelled every \SI{7}{s} from the moment each robot reached the same height on the slope.
With
little steering, the IMU heading of \pslopepen{} turned right by 18.7 and \SI{26.5}{\degree}
(Fig.~\ref{fig:fieldseries}b). \plevel{} needed a net 41 and \SI{37}{\degree} of left steering to end within \SI{4}{\degree}
of its start heading. Averaged over its two climbs, the RMS roll and
pitch rates of \pslopepen{} were 16.9 and \SI{12.0}{\degree/s}, below the 24.3 and \SI{17.7}{\degree/s} of \plevel{} and the 20.7 and
\SI{12.7}{\degree/s} of \pslopeonly{}, and close to those of \pconv{} (Fig.~\ref{fig:fieldseries}c,d). Both
slope-aware policies used less joint effort than \pconv{} on both climbs, \pslopepen{} 5.1 and \SI{2.1}{\percent} less
and \pslopeonly{} \SI{9.6}{\percent} less on each. \pslopeonly{} used 6.0 to \SI{9.1}{\percent}
less than \plevel{} for every choice of the climb's start and end in the logs. On flat sand, both used more than \pconv{} on every
crossing, and \pslopeonly{} drifted more than \plevel{}. \pslopepen{} crossed fastest, in \SI{23.8}{s} per \SI{4.9}{m}, while \plevel{} took 27.4, \pconv{} 27.6 and
\plevelpen{} \SI{34.7}{s} (means of four). On the slope, \pslopepen{} took longer than \plevel{} to climb between the
same start and end points, the reverse of their order on flat sand. Its two climbs took 48.3 and \SI{30.7}{s} under the forward command, and those of
\plevel{} 31.5 and \SI{23.8}{s}. In its first climb, the full command of \SI{0.4}{m/s} was reached after \SI{15}{s},
but within about \SI{1}{s} in its second climb and in both climbs of \plevel{}.
\pslopeonly{}, which has the slope factor but no terrain penalties, also climbed more slowly than \plevel{}, in
33.0 and \SI{29.1}{s}. We thus attribute the slower climbs to the slope factor. The policy trained with it expects less support from the tilted bed and so climbs more cautiously, while \levelrft{} overstates it.

%% file: sections/conclusion.tex
\section{Conclusion}
\label{sec:conclusion}

We presented \sloperft{}, which extends 3D-RFT to slopes with an analytical directional slope model identified from implicit MPM.
With MPM as the reference, it reduces the foot-force error of \levelrft{} 2.2 times on a held-out robot. RFT-trained policies
climbed loose slopes on which rigid-terrain training fails, in simulation and in a preliminary field trial. On a real
Mars-analogue slope, the rigid-terrain policy also climbed, but it sank deeper than the RFT-trained ones, slipped downward and
stalled once. Among the RFT-trained policies, with the same terrain penalties, our slope-aware ones earn \SI{15.2}{\percent} more total reward than \levelrft{}
ones on a \SI{35}{\degree} sand slope in simulation, and after both are fine-tuned on slopes, the slope-aware ones use \SI{7.1}{\percent} less
joint effort there.